\documentclass[runningheads]{llncs}
\usepackage[T1]{fontenc}
\usepackage[utf8]{inputenc}
\usepackage[english]{babel}
\usepackage{lmodern}
\usepackage{graphicx}
\usepackage{amsmath}
\usepackage{amssymb}
\usepackage{booktabs} 
\usepackage{multirow} 
\usepackage{float}    
\usepackage[hidelinks]{hyperref} 
\usepackage{array}    
\usepackage{indentfirst}
\usepackage{etoolbox}
\usepackage{soul}
\usepackage{tabularx}

\newcommand{\myhl}[2]{%
  \ifstrequal{#1}{colorMalignant}{\textbf{#2}}{%
  \ifstrequal{#1}{colorBenign}{\textsc{#2}}{%
  \ifstrequal{#1}{colorTexture}{\ul{#2}}{%
  \ifstrequal{#1}{colorBorder}{\textit{#2}}{%
  \ifstrequal{#1}{colorShade}{\textbf{\textit{#2}}}{#2}}}}}%
}

\begin{document}

\title{EndoVLG: Region-to-Region Vision-Language Modeling for Endoscopy Report Generation}
\titlerunning{EndoVLG: Region-to-Region VLM for Endoscopy Report Generation}

\author{Khanh Long Truong\inst{1} \and
        Tung Nguyen Vu\inst{1} \and
        Cong Nguyen Chi\inst{1} \and
        Trang Mai Xuan\inst{1}\orcidID{0000-0002-9666-0198}\thanks{Corresponding author.}}
\authorrunning{K. L. Truong et al.}

\institute{Applied AI Lab, Phenikaa University, Hanoi, Vietnam\\
\email{\{22010198,22010512\}@st.phenikaa-uni.edu.vn, \{cong.nguyenchi,trang.maixuan\}@phenikaa-uni.edu.vn}}

\maketitle

\begin{abstract}
Gastrointestinal endoscopy is essential for early cancer screening. However, diagnostic reports are still written manually. This is time-consuming and inconsistent, and busy clinicians often omit clinical detail. Automating report generation with multimodal large language models (MLLMs) is a natural direction, but existing MLLM approaches encode each endoscopic image as a single global feature vector. This dilutes small pathological cues, such as polyps, within surrounding-tissue noise, and it discards the surface-texture and geometric morphology that a professional report requires. We propose \textbf{EndoVLG} to address this gap: an automated endoscopy report generation framework built on a \textit{Fine-Grained Region-to-Region} mechanism that decomposes each image into three clinically meaningful streams (Global Context, Local Texture, and Geometry) instead of one undifferentiated feature vector, so that overall context and fine lesion detail are both preserved. \textbf{EndoVLG} is trained through a three-stage progressive strategy. The BKAI-IGH NeoPolyp dataset supplies image-mask pairs for vision-encoder pretraining and a balanced malignant/benign diagnostic-alignment stage. The large-scale Kvasir-VQA-x1 benchmark then provides complexity-stratified question-answer supervision for semantic alignment and LoRA-based report generation. On the Kvasir-VQA-x1 test set, EndoVLG outperforms the strongest published baseline on 5 of 8 standard NLG metrics, including the highest
BERT-F1 (95.78), while remaining competitive on the rest.
These results show that decoupling and re-fusing global, textural, and
geometric cues improves alignment with reference reports. Code is available at \url{https://github.com/khanhlong247/EndoVLG}.

\end{abstract}
\section{Introduction}

Gastrointestinal endoscopy is critical for early cancer screening. However, manual report writing remains time-consuming and observer-dependent, and physician fatigue leads to clinical omissions. Multimodal large language models (MLLMs) offer a path toward automated reporting. However, standard MLLM approaches encode each image as a single global feature vector. In endoscopy this dilutes subtle lesions, such as small polyps or ulcers, within surrounding healthy tissue. It also misses the fine surface texture and geometric morphology a clinically useful report depends on.

Region-focused report generation has already shown promise in radiology: methods such as Reg2RG~\cite{chen2025large} and
MedRegion-CT~\cite{kyung2025medregion} decouple texture and geometry from stable 3D CT volumes to sharpen lesion-level reasoning. Endoscopy poses a different challenge. Its 2D optical images vary with lighting, specular reflections, and fluid, and diagnosis depends on fine mucosal and pit-pattern texture rather than volumetric structure. Combined with the sparse region-level annotations available for endoscopy, this leaves existing region-focused ideas largely untested in this setting and pushes generic MLLM baselines toward ungrounded, formulaic descriptions. 

We propose \textbf{EndoVLG} to close this gap. EndoVLG extends region-focused reasoning to endoscopy by decomposing each image into three semantic streams, Global Context, Local Texture, and Anatomical Geometry, instead of a single flat feature vector, so that scene-level context and fine-grained lesion detail are captured separately rather than merged and diluted. The Global Context and Local Texture streams share a single UNet~\cite{ronneberger2015u} encoder. A separate ResNet-34~\cite{he2016deep} encoder extracts morphological features (shape, border, roughness) from the lesion segmentation mask. Hadamard product masking isolates each stream's computation to its relevant image region.

We propose a set of key contributions as follows:
\begin{itemize}
\item A multi-stream architecture that isolates lesion-focused
  computation (context, texture, geometry) via Hadamard product
  masking, adapting region-focused reasoning from CT report
  generation to the optical and textural characteristics of
  endoscopy.
\item A three-stage training strategy that pairs a balanced
  malignant/benign evaluation metric (Custom Score $S$) with progressive LoRA~\cite{hu2021lora} unfreezing to stabilize fine-tuning.
\item Benchmark evaluation on Kvasir-VQA-x1~\cite{gautam2025kvasir}, where EndoVLG achieves the highest BERT-F1 (95.78) among compared methods and leads on 5 of 8 standard NLG metrics.
\end{itemize}

\section{Related Work}

Automated medical report generation has shifted from traditional Encoder-Decoder pipelines to multimodal large language models (MLLMs), driving parallel progress in visual representation, fine-grained localization, and diagnostic guidance.

Early MLLM-based approaches relied on global image representations. CT2Rep \cite{hamamci2024ct2rep} generates CT tokens via an autoregressive causal 3D transformer, though whole-volume compression often discards subtle lesions. RadFM~\cite{wu2025towards} addresses this by coupling a 3D ViT with a Perceiver module to compress variable 2D/3D inputs into fixed-length tokens, yet the resulting representation remains a single pooled feature per scan.

To recover the local detail lost in global pooling, more recent frameworks instead mimic clinical workflows through region-level representations. Reg2RG~\cite{chen2025large} decouples local features into texture (cropped patches) and geometry (masks) branches to retain high-resolution details efficiently, while MedRegion-CT~\cite{kyung2025medregion} leverages a SAT-based~\cite{zhao2025large} mask-driven extractor that injects quantitative attributes (e.g., volume, diameter) into LLM prompts for grounded "Region-to-Region" generation.

In parallel, integrating LLMs into the generation pipeline has been shown to markedly enhance clinical reasoning and linguistic fluency, chiefly for chest- and brain-CT reporting: Dia-LLaMA~\cite{chen2025dia} pairs disease-aware attention with a prototype memory bank to prompt LLMs toward sparse abnormalities, while MEPNet~\cite{zhang2025mepnet} counters entity-learning bias by using joint attention and status scorers to convert learning states into guidance prompts. LoRA~\cite{hu2021lora} fine-tuning is widely adopted across these methods to adapt LLMs to clinical writing styles without catastrophic forgetting. Beyond fine-tuning, LLM generation can also be organized into modular pipelines: a training-free mixture-of-agents framework that grounds LLMs in knowledge graphs has achieved strong multi-document summarization across English and Vietnamese without task-specific training~\cite{Tuan2026ATM}.

Despite these advances, existing region-focused methods such as Reg2RG~\cite{chen2025large} and MedRegion-CT~\cite{kyung2025medregion} target static 3D CT volumes rather than dynamic 2D endoscopy, which is plagued by lighting shifts, specular reflections, and motion. Compounded by scarce regional annotations, LLM-driven report generators for other modalities such as Dia-LLaMA~\cite{chen2025dia} and MEPNet~\cite{zhang2025mepnet} still rely solely on globally pooled features, diluting subtle lesions within background tissue and leaving reports ungrounded from visual evidence; no comparable region-decoupled approach has been proposed for 2D endoscopy. Region-level texture and geometry decoupling therefore remains unexplored in 2D endoscopy: EndoVLG bridges this gap by transferring region-guided texture/geometry decoupling from 3D radiology to 2D endoscopic analysis.

\section{Method}
EndoVLG is built on multi-scale, multi-domain feature decoupling that captures both global context and local lesion details. Rather than a single image encoder, the pipeline splits into three parallel branches - Global, Texture, and Geometry Path - taking as input an endoscopic image $I \in \mathbb{R}^{H \times W \times 3}$ and segmentation mask $M \in \{0, 1\}^{H \times W}$. A Hadamard product $I_{roi} = I \odot M$ performs element-wise spatial masking that focuses computation on the polyp region, while the Texture and Geometry branches crop refined regions from $M$-derived coordinates to remove background noise, as shown in Fig.~\ref{fig:architecture}

\subsection{Multimodal Vision Encoders}

\subsubsection{Global Context Branch:}

This branch takes the full image $I$. We use a UNet~\cite{ronneberger2015u} Encoder $E_{\theta}$ as the backbone rather than a purely classification-oriented model, to preserve detailed spatial information: $f_g = E_{\theta}(I)$. The result passes through a Global Adapter (Linear $\to$ LayerNorm $\to$ GELU $\to$ Linear) into the language embedding space.

\subsubsection{Local Texture Branch:}

This branch captures the lesion's surface texture: $f_t = E_{\theta}(\text{Crop}(I \odot M))$, where the ROI is cropped and refined to remove healthy-tissue noise. Sharing encoder parameters $\theta$ with the Global branch synchronizes the feature space between context and surface detail while reducing computational cost.

\subsubsection{Geometry Branch:}

\begin{figure}[t!]
    \centering
    \includegraphics[width=0.95\textwidth]{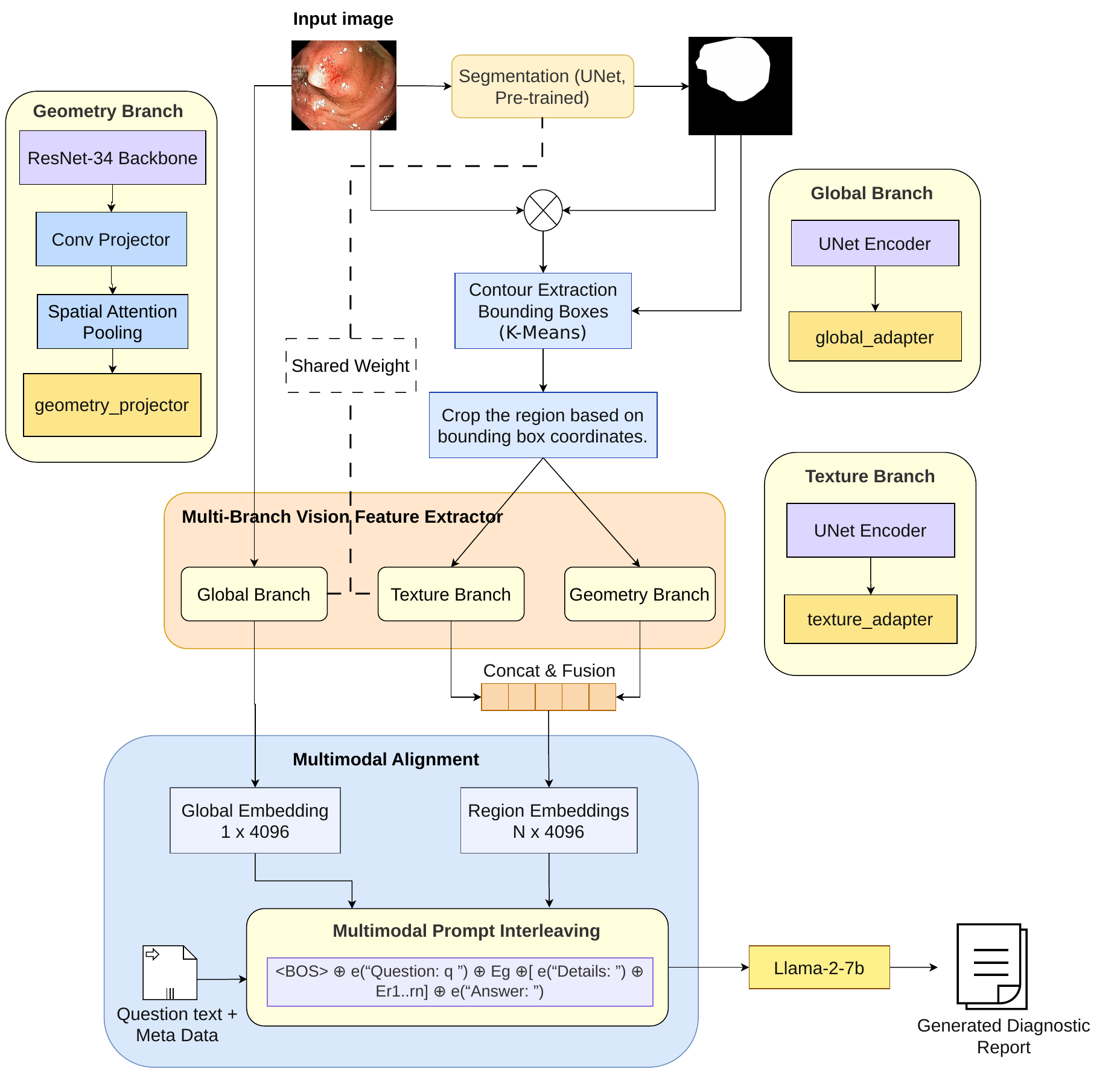}
    \caption{Overall architecture diagram of EndoVLG}
    \label{fig:architecture}
\end{figure}

While the branches above capture color and texture, the Geometry branch uses a ResNet-34~\cite{he2016deep} Encoder to process the binary mask $M$, extracting morphological features such as roughness, size, and border shape through a sequence of BasicBlocks: $f_{geo} = \text{Encoder}_{\text{Res34}}(M)$. Fig.~\ref{fig:architecture} illustrates how the three branches above are integrated into the overall EndoVLG architecture.

\subsubsection{Feature Fusion:}

The texture and geometry features of each region are concatenated, $f_{local} = [f_t; f_{geo}]$, and passed through a Fusion Layer (Linear $\to$ LayerNorm) that normalizes the combined vector and projects it into the region embedding $E_{r_1..r_n}$ consumed by the prompt (Section~\ref{sec:prompt_interleaving}).

\subsection{Multimodal Prompt Interleaving}
\label{sec:prompt_interleaving}

\begin{align*}
X_{\text{prompt}} = \; & \texttt{<BOS>} \oplus e(\text{``Question: } q \text{''}) \oplus E_g \\
& \quad \oplus \big[e(\text{``Details: ''}) \oplus E_{r_1..r_n}\big] \oplus e(\text{``Answer: ''})
\end{align*}
where $E_g$ is the global embedding, $E_{r_1..r_n}$ are the region embeddings (fused $f_{\text{local}}$); the part within $[\,]$ appears only when the image contains lesion regions ($n > 0$).

\vspace{0.1cm}
\begin{itemize}
\item \textbf{Training:} append $e(\text{answer}) \oplus \texttt{<EOS>}$ immediately after $X_{\text{prompt}}$; the cross-entropy loss is calculated only on this \textit{answer} portion (preceding tokens are assigned a label of $-100$).
\item \textbf{Evaluation / Inference:} the sequence terminates exactly at $X_{\text{prompt}}$ ---\allowbreak \textbf{without} the \textit{answer} portion---and the LLM autonomously \texttt{generates} the subsequent answer.
\end{itemize}

\subsection{Multi-stage Training Strategy}

\begin{figure}[t!]
    \centering
    \includegraphics[width=0.95\textwidth,height=0.4\textheight]{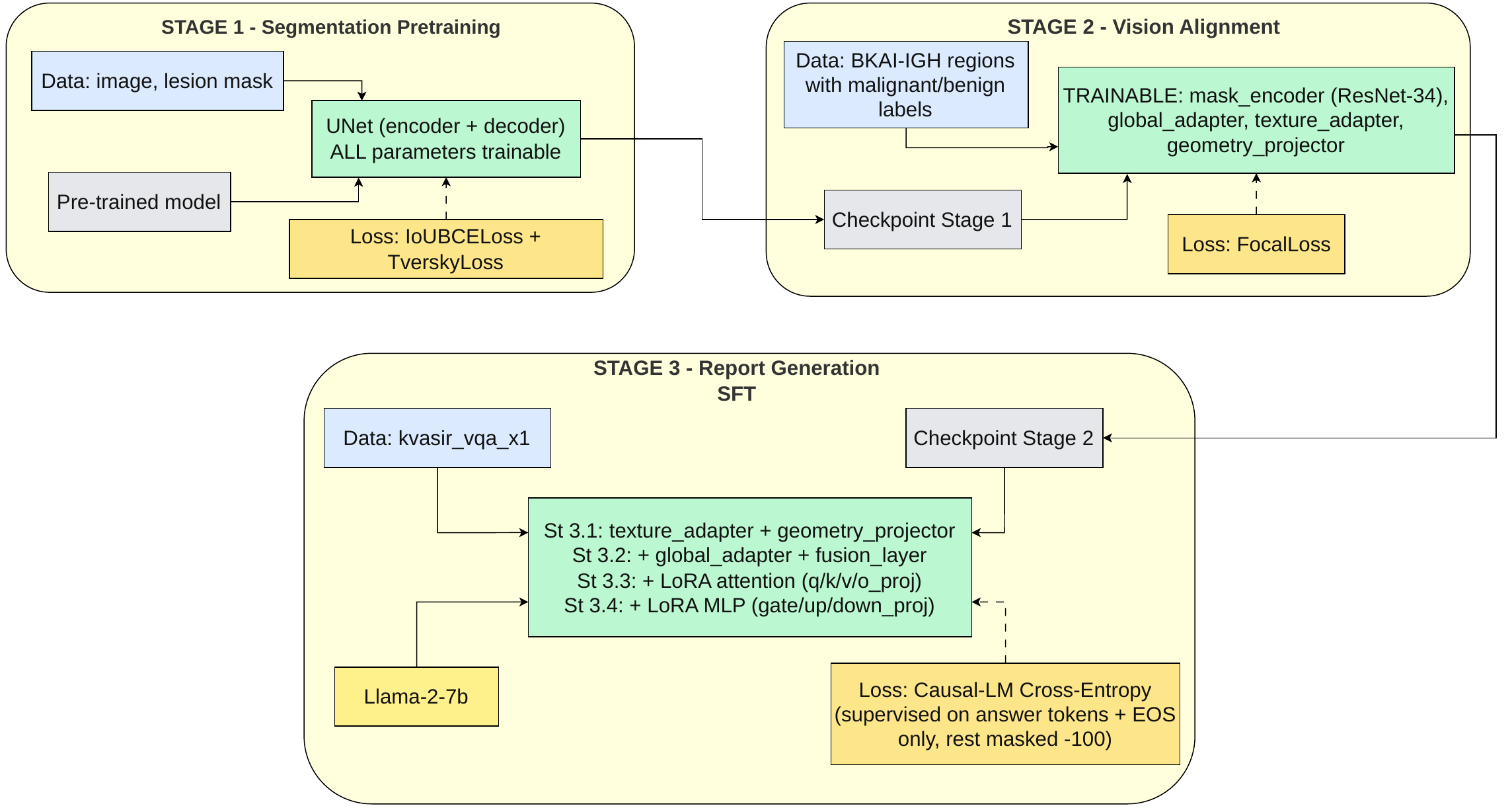}
    \caption{EndoVLG training pipeline}
    \label{fig:training_pipeline}
\end{figure}

EndoVLG is trained through three progressive stages that carry the model from basic visual feature extraction to complex language alignment, allowing it to internalize morphology and pathology before the report-synthesis task, as summarized in Fig.~\ref{fig:training_pipeline}. The first two stages (Vision Encoder Pre-training and Vision-Diagnostic Alignment) use BKAI-IGH NeoPolyp~\cite{bkai-igh-neopolyp} to establish a robust visual feature space for polyp-type lesions; the third stage (Semantic Alignment and Report Generation) uses Kvasir-VQA-x1~\cite{gautam2025kvasir} as the language data source, exploiting its scale and built-in complexity scores to train the language decoder.

\subsubsection{Stage 1: Vision Encoder Pre-training}
This stage optimizes the feature extractors, chiefly the UNet~\cite{ronneberger2015u} architecture, by training the encoders on a segmentation task to capture the geometric (Geometry) and surface-texture (Texture) properties of the tumor, establishing a strong visual feature space. The network is trained with a combined IoU-BCE and Tversky loss, and performance is quantified using the Dice Similarity Coefficient (DSC) and Intersection over Union (IoU) for spatial overlap.

\subsubsection{Stage 2: Vision-Diagnostic Alignment}
With the vision encoders frozen or lightly fine-tuned, a dedicated vision\_head maps Stage-1 features into prediction logits for BKAI-IGH NeoPolyp's Neoplastic and Non-neoplastic classes, which we refer to as Malignant and Benign below for clinical readability. To address data imbalance and the clinical cost of a missed diagnosis, we optimize a custom evaluation metric (Custom Score - $S$) that measures overall capability while strictly penalizing bias between the two classes:
$$S = (ACC_{mal} + ACC_{ben}) \times (1 - |ACC_{mal} - ACC_{ben}|)$$
Here $ACC_{mal} = TP/(TP+FN)$ and $ACC_{ben} = TN/(TN+FP)$ are the malignant- and benign-case accuracies, forcing the model toward balanced performance across both groups instead of memorizing the majority class.

The formula combines two complementary terms: the \textbf{overall-performance term} $(ACC_{mal} + ACC_{ben})$, corresponding clinically to Sensitivity and Specificity, whose maximization ensures both good pathological detection and few false positives; and the \textbf{balance-penalty term} $(1 - |ACC_{mal} - ACC_{ben}|)$, which drives $S$ toward 0 whenever the model becomes skewed toward one class (e.g., strong on benign cases but missing malignant ones), even if one individual $ACC$ is high.

$S$ therefore reaches its maximum only when the model is simultaneously accurate and near-perfectly balanced ($ACC_{mal} \approx ACC_{ben}$), directly mitigating the clinical risk of a diagnostic system that favors the majority (typically benign) class at the cost of missed malignant tumors. Unlike balanced accuracy, $(ACC_{mal}+ACC_{ben})/2$, which is invariant to the gap between the two class accuracies, $S$ multiplies the same sum by a penalty that shrinks toward 0 as that gap grows, so it is stricter on imbalance; we have not compared it empirically against balanced accuracy or Matthews correlation coefficient, which we leave to future work.

\subsubsection{Stage 3: Semantic Alignment and Report Generation}
The final stage integrates the visual features into the large language model Llama-2~\cite{touvron2023llama} through an MLP Projector and fine-tunes it using LoRA (Low-Rank Adaptation), using the Kvasir-VQA-x1~\cite{gautam2025kvasir} dataset as the language supervision source. The weights of the vision encoders (UNet~\cite{ronneberger2015u} and ResNet-34~\cite{he2016deep}) are initialized from the best checkpoint of Stage 2 and kept in \texttt{eval} mode throughout this stage, while the remaining components of the model are trained according to a progressive-unfreezing schedule consisting of four consecutive phases:
\begin{enumerate}
    \item \textbf{Warm-up:} only the Texture Adapter and Geometry Projector are unfrozen, letting local-region features adapt to the LLM's embedding space before affecting the whole pipeline.
    \item \textbf{Expansion:} the Global Adapter and Fusion Layer join the trainable set, synchronizing global and local branches.
    \item \textbf{Local LoRA integration:} LoRA adapters activate on Llama-2's~\cite{touvron2023llama} attention matrices (\texttt{q/k/v/o\_proj}), so the model begins learning medical report style alongside the visual projection layers.
    \item \textbf{Full fine-tuning:} all LoRA adapters, including the \texttt{gate/up/down\_proj} layers, are unfrozen, with the learning rate reset and the cosine scheduler reinitialized to avoid gradient instability from the sudden increase in trainable parameters.
\end{enumerate}

To exploit the built-in complexity score (scale $1$-$3$) of Kvasir-VQA-x1~\cite{gautam2025kvasir}, we apply a curriculum-aware sampling strategy that retains all highest-complexity samples (complexity $=3$, questions synthesized from multiple original question-answer pairs) in the training set, ensuring exposure to multi-step reasoning structures. Optimization uses AdamW with gradient accumulation and mixed-precision (\texttt{bfloat16}) training; hyperparameters are detailed in Section~4.3.

\section{Experiments}

\subsection{Dataset Overview}

\subsubsection{BKAI-IGH NeoPolyp}

BKAI-IGH NeoPolyp~\cite{bkai-igh-neopolyp,lan2021neounet} is a Vietnamese dataset jointly contributed by BKAI (Hanoi University of Science and Technology) and the Institute of Gastroenterology and Hepatology, Hai Phong, officially released through the IEEE ISBI 2022 "NeoPolyp-Small Video Challenge" and the AIHub "Polyp Segmentation \& Classification" challenge, and introduced alongside the NeoUNet segmentation model~\cite{lan2021neounet}. It combines segmentation and classification in a single color mask - red ([255,0,0]) for Neoplastic (potentially malignant) polyps such as adenomas, green ([0,255,0]) for Non-neoplastic (benign) polyps such as hyperplastic polyps, and black for background - and consists of 1,000 image pairs (endoscopic image and color mask) captured on modern endoscopy systems using image-enhancement modes such as Fujifilm's LCI and BLI to highlight the vascular structure of the polyp surface.

\subsubsection{Kvasir-VQA-x1}

From Stage 3 onward, we use the public benchmark \textbf{Kvasir-VQA-x1}~\cite{gautam2025kvasir}, a large-scale medical visual question answering (VQA) dataset for gastrointestinal endoscopy released by the SimulaMet research group, and used as the official benchmark of the MediaEval Medico 2025 VQA challenge~\cite{gautam2025medico}. Built on the image foundation of HyperKvasir~\cite{borgli2020hyperkvasir} and Kvasir-Instrument~\cite{jha2021kvasir}, it inherits $6{,}500$ endoscopic images and $58{,}849$ original question-answer pairs from Kvasir-VQA~\cite{gautam2024kvasirvqa}, then expands these to $159{,}549$ new, more reasoning-intensive pairs via a structured pipeline that uses Qwen3-30B-A3B~\cite{yang2025qwen3} to merge and rephrase the originals. Each pair carries a \textit{complexity score} from $1$ to $3$ (the number of original questions merged). We cast report generation as answering these grounded questions about a lesion's type, size, location, count, and color -- short, templated answers rather than free-text clinical narratives, a scope we make explicit in the Limitations.

\subsection{Data Preprocessing}
\label{sec:kmeans_region}

To feed EndoVLG with refined ROI (region-of-interest) features, we convert raw segmentation masks into structured metadata for extracting texture and geometry images. The main challenge is that a single frame may contain multiple polyps under the same class label, so we combine color filtering with K-Means clustering to separate spatial entities: pixels belonging to the malignant (Red) or benign (Green) class are first filtered by an RGB threshold $C_{target}$, giving pixel set $P = \{(x, y) \mid I_{mask}(x, y) \approx C_{target}\}$; K-Means then groups $P$ into $k$ spatially disjoint clusters, minimizing $\arg\min_{S} \sum_{j=1}^{k} \sum_{p \in S_j} ||p - \mu_j||^2$, since a single bounding box over a scattered region would introduce excessive background noise.

The optimal $k$ (from 1 to $max\_boxes$) is chosen via a coverage-ratio metric $\rho = \text{Area}(Mask) / \sum_{j=1}^{k} \text{Area}(B_j)$, comparing actual mask area to the area of the enclosing boxes $B_j$; $k$ is increased whenever $\rho$ falls below a threshold of $0.6$, so boxes are drawn as tightly as possible around each lesion.

Given the resulting bounding boxes $B = [x_{min}, y_{min}, x_{max}, y_{max}]$, we crop the original image and mask to obtain the Texture image $I_{crop} = \text{Crop}((I \odot M), B)$ and Mask image $M_{crop} = \text{Crop}(M, B)$ for the Texture and Geometry Paths, respectively, and normalize the coordinates to $[0, 1000]$ so the LLM can interpret spatial position: $x_{norm} = \lfloor x/W \cdot 1000 \rfloor$, $y_{norm} = \lfloor y/H \cdot 1000 \rfloor$.

\begin{figure}[t!]
    \centering
    \begin{tabular}{cc}
        \includegraphics[width=0.5\textwidth]{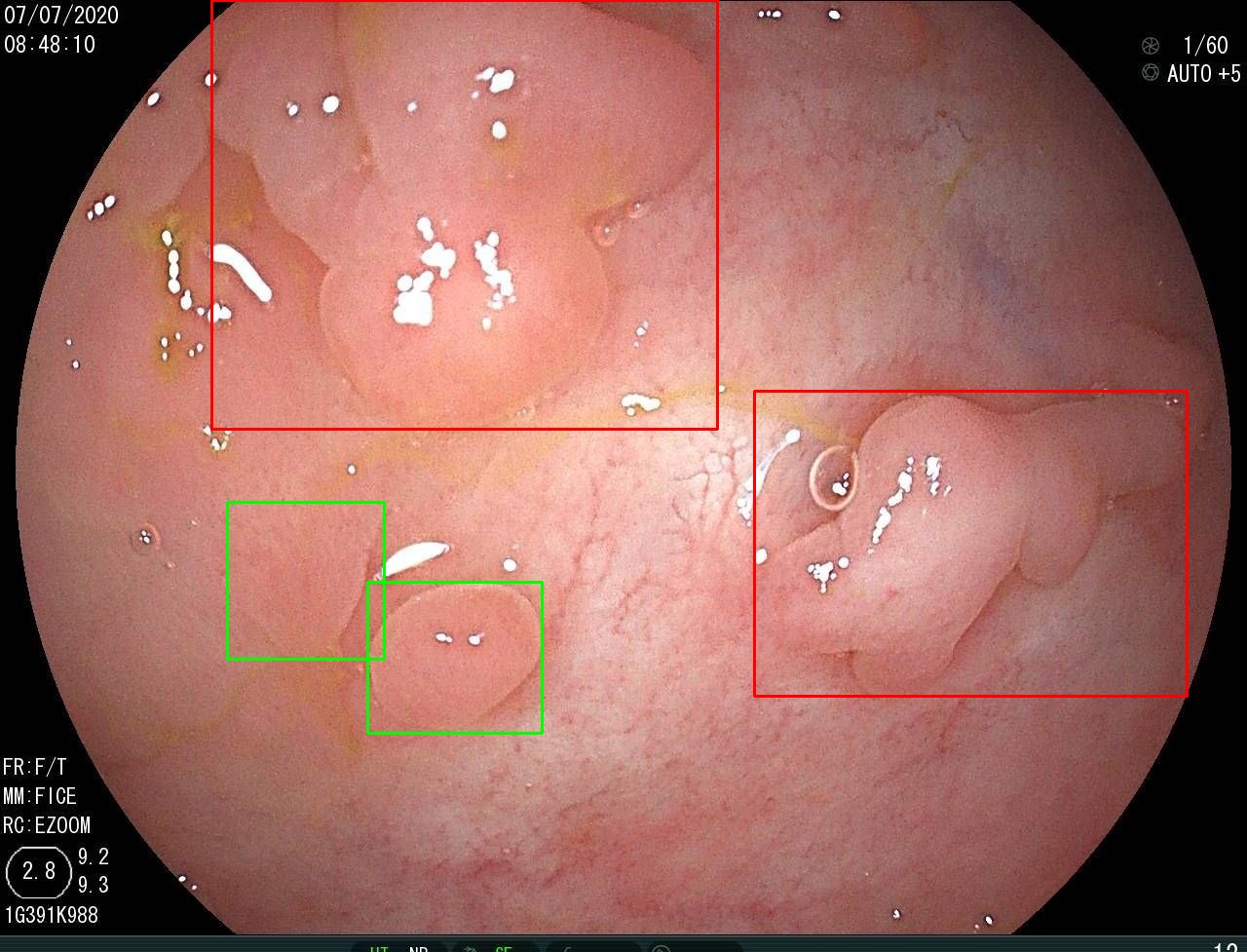} &
        \includegraphics[width=0.5\textwidth]{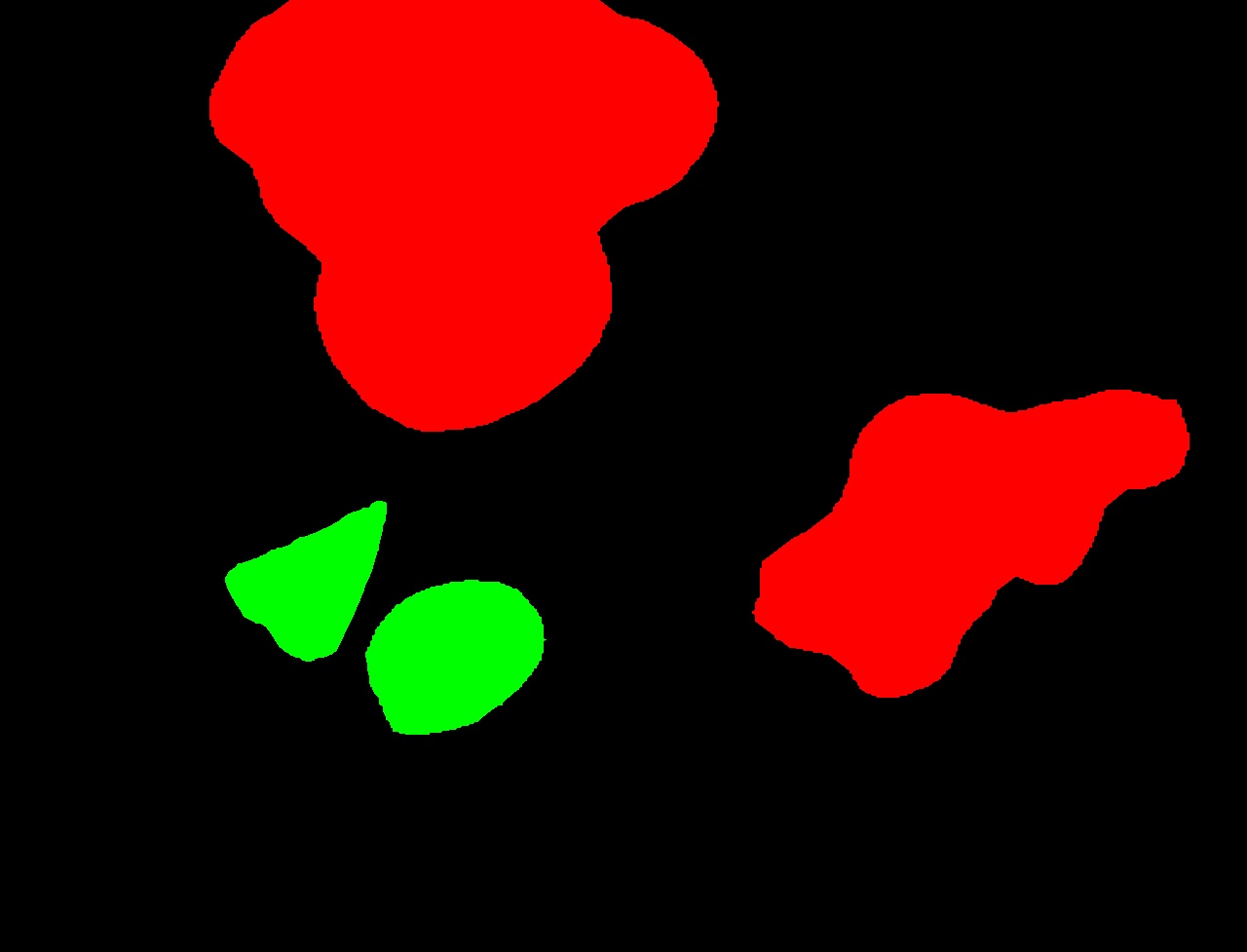}
    \end{tabular}
    \caption{Results of the K-Means-based bounding box algorithm with coverage optimization}
    \label{fig:bbox_kmeans}
\end{figure}

Fig.~\ref{fig:bbox_kmeans} illustrates the resulting bounding boxes on a representative image and its corresponding mask.

\subsection{Training Configuration Details}

\begin{itemize}
    \item Hardware: NVIDIA RTX 8000 48GB.
    \item Training strategy: Stages 1-2 on BKAI-IGH NeoPolyp~\cite{bkai-igh-neopolyp}, Stage 3 on Kvasir-VQA-x1~\cite{gautam2025kvasir}. Stage 1 fine-tunes UNet~\cite{ronneberger2015u} to recognize tumors; Stage 2 trains ResNet-34~\cite{he2016deep} with UNet to learn geometric/surface features, optimizing Custom Score $S$; Stage 3 applies the four-phase progressive-unfreezing schedule described above.
    \item Stage 3 hyperparameters: AdamW optimizer, LoRA rank $r=32$, $\alpha=32$, initial learning rate $2\times10^{-5}$ (reset to $1\times10^{-5}$ at the Phase-4 full fine-tuning transition, with weight decay $0.1$), batch size $32$ with gradient accumulation over $20$ steps (effective batch size $640$), trained for up to $25$ epochs with the reported checkpoint taken at epoch $24$ (best validation loss); full configuration is in the released code.
\end{itemize}

\subsection{Dataset Split}

For Stages 1 and 2, we split the BKAI-IGH NeoPolyp~\cite{bkai-igh-neopolyp} dataset into 3 parts - train, validate, and test - as shown in Table~\ref{tab:dataset_split_academic}:

\begin{table}[t!]
\centering
\caption{Split of the BKAI-IGH NeoPolyp~\cite{bkai-igh-neopolyp} dataset (Stages 1-2)}
\label{tab:dataset_split_academic}
\renewcommand{\arraystretch}{1.2}
\setlength{\tabcolsep}{14pt}
\begin{tabular}{lcccc}
\toprule
\textbf{Dataset name} & \textbf{Sample quantity} & \textbf{Train} & \textbf{Validate} & \textbf{Test} \\
\midrule
BKAI-IGH~\cite{bkai-igh-neopolyp} & 1000 & 700 & 100 & 200 \\
\bottomrule
\end{tabular}
\end{table}

For Stage 3, we split Kvasir-VQA-x1's~\cite{gautam2025kvasir} training pool at the image level into Train and Validate, so no image appears in both; Test instead uses the dataset's own official test partition directly. We later found this official Test partition is not image-disjoint from the Train/Validate pool (Limitations), so the split as a whole is not fully image-disjoint, only Train vs. Validate is. Table~\ref{tab:kvasir_vqa_split} presents the actual figures currently used across all three subsets, with the corresponding question-answer pairs mapped back from each image subset.

\begin{table}[t!]
\centering
\caption{Split of the Kvasir-VQA-x1~\cite{gautam2025kvasir} dataset (Stage 3)}
\label{tab:kvasir_vqa_split}
\renewcommand{\arraystretch}{1.2}
\setlength{\tabcolsep}{14pt}
\begin{tabular}{lccc}
\toprule
\textbf{Subset} & \textbf{Images} & \textbf{Q\&A pairs} & \textbf{Image ratio} \\
\midrule
Train & 5,590 & 128,788 & 54.4\% \\
Validate & 621 & 14,776 & 6.0\% \\
Test & 4,058 & 15,955 & 39.5\% \\
\bottomrule
\end{tabular}
\end{table}

\begin{table}[b!]
\centering
\caption{Report-generation performance comparison between EndoVLG and baseline models on the Kvasir-VQA-x1~\cite{gautam2025kvasir} test set.}
\label{tab:nlg_results}
\renewcommand{\arraystretch}{1.2}
\setlength{\tabcolsep}{10pt}
\resizebox{\linewidth}{!}{%
\begin{tabular}{lccc}
\toprule
\textbf{Metric} & \textbf{FL2\_VQA\_MT~\cite{safwan2025multi}} & \textbf{Q-VL-ft-3333~\cite{gautam2025kvasir}} & \textbf{EndoVLG (Ours)} \\
\midrule
ROUGE-1 & 68.28 & 71.60 & \textbf{73.15} \\
ROUGE-2 & 49.54 & 53.40 & \textbf{54.46} \\
ROUGE-L & 65.31 & 69.00 & \textbf{70.07} \\
METEOR  & 65.15 & \textbf{68.90} & 68.78 \\
CHRF++  & 63.79 & \textbf{67.91} & 67.33 \\
BLEU-4  & 45.39 & 47.80 & \textbf{48.22} \\
BERT-F1 & 94.79 & 95.40 & \textbf{95.78} \\
BLEURT  & -     & \textbf{0.404} & 0.390 \\
\bottomrule
\end{tabular}%
}
\end{table}

\subsection{Evaluation Metrics}

Report-synthesis performance is measured on eight metrics: (i) lexical/n-gram overlap -- ROUGE-1, ROUGE-2, ROUGE-L~\cite{lin2004rouge}, METEOR~\cite{banerjee2005meteor}, CHRF++ \cite{popovic2017chrf++}, and BLEU-4~\cite{papineni2002bleu} -- and (ii) semantic similarity, comprising BERTScore-F1 (BERT-F1) \cite{zhang2019bertscore}, which uses RoBERTa-large contextual embeddings, and \textbf{BLEURT}~\cite{sellam2020bleurt}, a learned metric pretrained on noise-perturbed synthetic sentence pairs and fine-tuned on human judgments to capture fluency and semantic nuance beyond embedding distance.

\subsection{Experimental Results}
\label{sec:kvasir_benchmark_results}

We compare EndoVLG against two published baselines on Kvasir-VQA-x1: FL2\_VQA\_MT~\cite{safwan2025multi} and Qwen2.5-VL-ft~\cite{Qwen2.5-VL} (Q-VL-ft-3333)~\cite{gautam2025kvasir}. For FL2\_\allowbreak VQA\_\allowbreak MT we report its official private-test-set numbers (its ROUGE/\allowbreak METEOR/\allowbreak BLEU-4/\allowbreak CHRF++ figures sit on an 80/20 validation split and are higher; we do not use those). Results are in Table~\ref{tab:nlg_results}, best value per row (metric) in bold.

EndoVLG surpasses the strongest baseline (Q-VL-ft-3333) on $5/8$ metrics: ROUGE-1 ($73.15$ compared to $71.60$), ROUGE-2 ($54.46$ compared to $53.40$), ROUGE-L ($70.07$ compared to $69.00$), BLEU-4 ($48.22$ compared to $47.80$), and BERT-F1 ($95.78$ compared to $95.40$), with Q-VL-ft-3333 retaining only a slight edge on METEOR and CHRF++ (under $0.6$ points) and on BLEURT. EndoVLG also outperforms every published metric of FL2\_VQA\_MT. This indicates that decoupling and re-fusing the Global-Texture-Geometry streams helps the model both grasp the pathological nature of the lesion and generate text closely following the phrasing of the ground truth, rather than one at the expense of the other. The small remaining gaps on METEOR, CHRF++, and BLEURT likely reflect that Llama-2-7b~\cite{touvron2023llama}, though LoRA fine-tuned, sometimes phrases a diagnostically equivalent answer differently from the reference - expected under token-level cross-entropy SFT on a dataset like Kvasir-VQA-x1~\cite{gautam2025kvasir}, which contains many phrasing variants for the same clinical event (e.g., dozens of variants of "no polyp detected").

\subsection{Ablation experiment}
\label{sec:ablation}
To quantify each stream's contribution to the fused LLM input, we zero out $E_g$ or the fused Region embedding $E_{r_1..r_n}$ (Texture+Geometry, Section~\ref{sec:prompt_interleaving}) on the trained EndoVLG checkpoint and re-evaluate on the Kvasir-VQA-x1 test set, isolating each branch's effect without retraining a separate model per variant. Table~\ref{tab:ablation_results} reports two variants, using ``w/o'' (without) to denote the removed branch: the Global-only variant (\textbf{w/o region}) and the Region-only variant (\textbf{w/o global}), against the full model.

\begin{table}[t!]
\centering
\caption{Ablation results on the Kvasir-VQA-x1 test set (modality-sensitivity analysis on the trained checkpoint).}
\label{tab:ablation_results}
\renewcommand{\arraystretch}{1.2}
\setlength{\tabcolsep}{10pt}
\resizebox{\linewidth}{!}{%
\begin{tabular}{lccc}
\toprule
\textbf{Metric} & \textbf{w/o global} & \textbf{w/o region} & \textbf{EndoVLG (Full)} \\
\midrule
ROUGE-1 & 24.41 & 68.94 & \textbf{73.15} \\
ROUGE-2 & 7.55  & 49.34 & \textbf{54.46} \\
ROUGE-L & 20.49 & 65.67 & \textbf{70.07} \\
METEOR  & 25.48 & 64.71 & \textbf{68.78} \\
CHRF++  & 31.84 & 64.05 & \textbf{67.33} \\
BLEU-4  & 3.24  & 43.33 & \textbf{48.22} \\
BERT-F1 & 87.87 & 95.14 & \textbf{95.78} \\
BLEURT  & -0.70 & 0.30  & \textbf{0.39} \\
\bottomrule
\end{tabular}%
}
\end{table}

Compared to w/o region (a Global-only baseline resembling conventional whole-image MLLMs), EndoVLG (Full) improves \textit{all eight} metrics (e.g.\ ROUGE-1 $68.94\rightarrow73.15$, BLEU-4 $43.33\rightarrow48.22$), confirming region-level detail consistently sharpens lesion description. Conversely, w/o global degrades sharply: lacking a holistic anchor, the causal decoder cannot recover the clinical context that normally precedes and conditions $E_{r_1..r_n}$ (Section~\ref{sec:prompt_interleaving}). The two branches are thus complementary and non-substitutable, and their fusion in EndoVLG yields the best score on every metric.

\section{Conclusion}

We proposed EndoVLG, a multimodal framework for automating
gastrointestinal endoscopy report synthesis. By combining a
multi-stream feature extraction architecture with a three-stage
training strategy and a fine-grained region-alignment mechanism,
EndoVLG moves beyond methods that rely solely on global image
features. On the Kvasir-VQA-x1 test set, EndoVLG outperforms the
strongest baseline (Q-VL-ft-3333) on 5 of 8 evaluation metrics
(ROUGE-1, ROUGE-2, ROUGE-L, BLEU-4, and BERT\allowbreak-F1) and outperforms
FL2\_\allowbreak VQA\_\allowbreak MT on all of its published metrics, producing reports that are linguistically consistent with reference ground truth.

\textbf{Limitations.} The task evaluated here is grounded endoscopic VQA on Kvasir-VQA-x1's short question-answer pairs, not generation of full free-text clinical reports; we use "report" to mean the concatenation of attribute-grounded answers for a lesion, and evaluating on real structured reports is future work. Train and Validate are split at the image level with no overlap between them, but Test uses Kvasir-VQA-x1's official test partition, which we found is not fully image-disjoint from Train/Validate; this is why the three subsets in Table~\ref{tab:kvasir_vqa_split} sum to more images than the $6{,}500$ base images in Section~4.1, and it means the gains in Table~\ref{tab:nlg_results} should be read with this caveat rather than as a strictly held-out evaluation. Likewise, the FL2\_VQA\_MT and Q-VL-ft-3333 numbers in Table~\ref{tab:nlg_results} are taken from their original papers rather than re-run by us on our exact split, so the comparison is indicative rather than strictly like-for-like; re-running all methods on one fixed split with multiple seeds is left to future work. The inference-time masks for Kvasir-VQA-x1 are produced by the Stage-1 UNet trained only on BKAI-IGH NeoPolyp, and we do not report their segmentation quality on the target images, which the Texture and Geometry branches depend on. Results in Table~\ref{tab:nlg_results} reflect a single training run, and Table~\ref{tab:ablation_results} zeroes embeddings on the already-trained model rather than retraining each variant, so it indicates sensitivity to missing input rather than the contribution of streams learned independently; it also does not isolate the three-stage curriculum, progressive unfreezing, or the Custom Score $S$ from one another, and Stage 1--2 results (DSC/IoU, $S$) are not reported in this paper. Reporting variance across multiple seeds, retrained single-stream variants, and ablating the training strategy itself would strengthen confidence in the closer metric margins. Finally, our evaluation is based on automatic NLG metrics, which capture
linguistic and semantic alignment with reference reports;
complementing these with clinically meaningful measures (lesion type/count/size/location correctness, hallucination rate) and expert clinician review would provide
further evidence of the reports' clinical utility.

Beyond raw metric gains, EndoVLG's design goal is to connect image-level evidence with clinical vocabulary through an interpretable, attribute-grounded pipeline that could, in future work, ease the administrative burden on medical staff and support more standardized diagnostic reporting; confirming this potential will require user studies with practicing endoscopists rather than automatic text metrics alone. Future work will also
extend EndoVLG to larger-scale endoscopic video datasets and explore lighter model variants suitable for deployment in hospital endoscopy systems, as a step toward real-time diagnostic support.

%
%

\bibliographystyle{splncs04}
\bibliography{refs}

\end{document}